\documentclass[3p,times,12pt]{elsarticle}

\usepackage[T1]{fontenc}
\usepackage{amsmath}
\usepackage{booktabs}
\usepackage{tabularx}
\usepackage{array}
\usepackage{graphicx}
\usepackage{placeins}
\usepackage[hidelinks]{hyperref}

\biboptions{sort&compress}

\newcolumntype{L}{>{\raggedright\arraybackslash\hspace{0pt}}X}
\newcolumntype{P}[1]{>{\raggedright\arraybackslash\hspace{0pt}}p{#1}}

\begin{document}

\begin{frontmatter}

\title{Hierarchical Sim-GraphRAG for LLM-Assisted Conceptual Design of a Dual-Arm Space Robot Capturing Tumbling Targets}

\author[kaist]{Hyeon-Ho Yang}
\author[kaist]{Keon-Ik Jang}
\author[kaist]{Eun-Ho Jung}
\author[kaist]{Jae-Hung Han\corref{cor}}
\ead{jaehunghan@kaist.ac.kr}
\cortext[cor]{Corresponding author.}

\affiliation[kaist]{organization={Department of Aerospace Engineering, Korea Advanced Institute of Science and Technology},
            addressline={291 Daehak-ro, Yuseong-gu},
            city={Daejeon},
            postcode={34141},
            country={Republic of Korea}}

\begin{abstract}
Conceptual design of a free-flying dual-arm space robot for tumbling-target capture requires multibody dynamics (MBD) simulations across diverse mission conditions. High solver cost restricts the number of design of experiments (DOE) cases evaluated at the early design stage. Conventional surrogate models and key performance indicator (KPI) tables also reduce time-history data to summary metrics that omit contact sequences and joint saturation behaviors. This study presents a hierarchical Simulation-Graph Retrieval-Augmented Generation (Sim-GraphRAG) framework for large language model (LLM)-assisted conceptual design. The framework combines a three-layer nondimensional DOE of feasible arm geometries with a simulation property graph that connects KPIs and phase-partitioned contact histories through group summaries, paired comparison links, and contact-posture links. Comparative evaluations with two commercial LLMs assess Sim-GraphRAG against KPI-table querying, dense text retrieval, and a Gaussian-process surrogate on a multi-class MBD capture dataset. On recorded-case queries, Sim-GraphRAG achieves higher accuracy with fewer retrieved records and lower token usage than text retrieval, and resolves contact-sequence and failure-mode questions that cannot be answered from KPI tables. At unexplored design points, Sim-GraphRAG outperforms dense text retrieval with fewer input tokens, matches the capture-probability accuracy of the Gaussian-process surrogate, and estimates contact-history quantities outside the scope of KPI-based surrogates. In an iterative arm-sizing demonstration, newly simulated candidate designs are appended directly to the graph without surrogate refitting.
\end{abstract}


\end{frontmatter}

\section{Introduction}\label{sec:introduction}
On-orbit servicing and active debris removal missions target malfunctioning satellites and spent upper stages that tumble without dedicated docking interfaces~\cite{floresabad,shan}. Although Inaba and Oda~\cite{inaba} demonstrated autonomous capture of a cooperative target on Engineering Test Satellite VII (ETS-VII), capturing an uncooperative tumbling target remains difficult~\cite{papadopoulos2021survey,alizadeh2024}. Photometric measurements show that defunct satellites and rocket bodies rotate over a wide range of angular rates~\cite{silha2018}. Continuous target rotation during approach introduces oblique impacts and post-contact motion that must be accommodated by the capture manipulator.

In a free-floating or free-flying space robot, arm motion and contact forces couple dynamically with the base spacecraft~\cite{dubowsky1993,kim2026dualarm}, so capture stability depends on arm geometry, joint torque limits, and base attitude control~\cite{lee2026takeover}. For a given manipulator geometry, prior studies have addressed non-contact arm--base coupling, contact-phase stabilization, and capture planning. Jang et al.~\cite{jang} proposed omnidirectionality-based nonlinear model predictive control for trajectory planning of a free-floating space manipulator. For the contact phase, Stolfi et al.~\cite{stolfi2017} combined impedance and proportional-derivative control to maintain a stable first contact with a non-cooperative target, and Nagaoka et al.~\cite{nagaoka2018} detumbled and captured a spinning object through repeated impacts. For an unknown tumbling target, Peng et al.~\cite{peng2019} estimated the motion and inertia parameters with a hybrid Kalman filter and planned coordinated dual-arm capture trajectories from the estimates. Studies on dual-arm configuration design, by contrast, have relied on manipulability indices, multi-objective posture criteria, and closed-chain inertia matching~\cite{zhang2016,yan2020,xue2025}. Such kinematic and inertia metrics guide nominal posture selection but cannot predict contact impacts, joint torque saturation, or pad slip-out during tumbling capture. Conceptual arm sizing therefore requires both kinematic feasibility checks and multibody dynamics (MBD) simulation.

Using MBD simulation for conceptual arm sizing involves two practical difficulties. First, compliant-contact simulations across tumbling conditions are computationally expensive, which limits the number of cases in a design of experiments (DOE) study~\cite{sacks}. Standard space-filling methods such as Latin hypercube sampling (LHS)~\cite{mckay} can also generate kinematically unreachable arm--target pairs unless geometric feasibility is enforced. Second, simulation outputs are usually reduced from time-history data into key performance indicator (KPI) tables or Gaussian-process (GP) surrogates~\cite{jones1998,rasmussen}. Such summaries represent parametric trends but discard contact sequences, joint saturation durations, and failure mechanisms such as pad slip-out or impact rebound.

Interactive reuse of completed MBD simulations during conceptual design therefore requires a knowledge representation that preserves both population-level DOE trends and individual contact histories. Case-based reasoning systems, design databases, and simulation ontologies store and reuse past design and analysis knowledge~\cite{aamodt,fu2013,kestel2019}, yet they do not connect DOE group statistics with time-resolved contact histories. To preserve relational structure in simulation archives, Pakiman et al.~\cite{pakimanFeatures,pakimanRank} represented finite-element crash simulations in a graph database with energy-absorption features and ranked similar simulations with graph algorithms. In parallel, Lewis et al.~\cite{lewis} introduced retrieval-augmented generation (RAG) to ground large language model (LLM) outputs in external records for natural-language querying. Graph-based RAG methods then extended text retrieval to graph-structured knowledge. Edge et al.~\cite{edge} built an entity knowledge graph with community summaries for query-focused summarization. Sarmah et al.~\cite{hybridrag} combined knowledge-graph retrieval with vector similarity search, and Cai et al.~\cite{caiSimGRAG} matched a graph pattern generated from the query against candidate subgraphs. LLM-based methods have also been applied to engineering-diagram querying, manufacturing decision support, and conceptual aircraft design~\cite{chatpid,maka,tongaircraft}.

Applying dense text retrieval or general graph-based RAG to an MBD simulation archive still leaves two gaps. Dense text retrieval returns isolated case records under a bounded retrieval limit, so it misses exact DOE group counts and paired comparisons while consuming large token volumes. Existing entity- and knowledge-graph RAG methods also lack explicit representations of DOE factor nesting and contact-posture similarity across simulated encounters.

To address these gaps, this study proposes hierarchical Simulation-Graph Retrieval-Augmented Generation (Sim-GraphRAG) for LLM-assisted conceptual design of a free-flying dual-arm space robot capturing tumbling targets. The framework structures completed MBD simulations into a property graph that supports joint querying of DOE group statistics and individual contact histories. The main contributions of this study are summarized as follows:
\begin{enumerate}
\item \textbf{Layered DOE and automated MBD capture framework}: A three-layer nondimensional DOE is coupled with an automated MBD co-simulation framework to evaluate kinematically feasible arm designs across three chaser mass classes.
\item \textbf{Hierarchical Sim-GraphRAG representation and update}: A simulation property graph connects summary KPIs and phase-partitioned contact histories through DOE group nodes, paired comparison links, and contact-posture links, allowing newly simulated candidate designs to be appended directly without surrogate refitting.
\item \textbf{Comparative evaluation and iterative design demonstration}: Two commercial LLMs are evaluated against KPI-table querying, dense text retrieval, and a GP surrogate on recorded-case retrieval and unexplored design-point prediction, followed by a closed-loop arm-sizing cycle on an expanded graph.
\end{enumerate}

The remainder of this paper is organized as follows. Section~\ref{sec:framework} describes the capture simulation model, three-layer DOE, and dataset trends. Section~\ref{sec:method} formulates the simulation graph, phase-partitioned scenario records, and incremental update procedure. Section~\ref{sec:evaluation} presents the comparative evaluation and iterative design demonstration. Section~\ref{sec:conclusion} presents the conclusions.

\section{Multibody capture simulation framework}\label{sec:framework}
\subsection{Dual-arm capture simulation model}\label{sec:simulation}
\begin{figure}[!tb]
\centering
\includegraphics[width=0.97\linewidth]{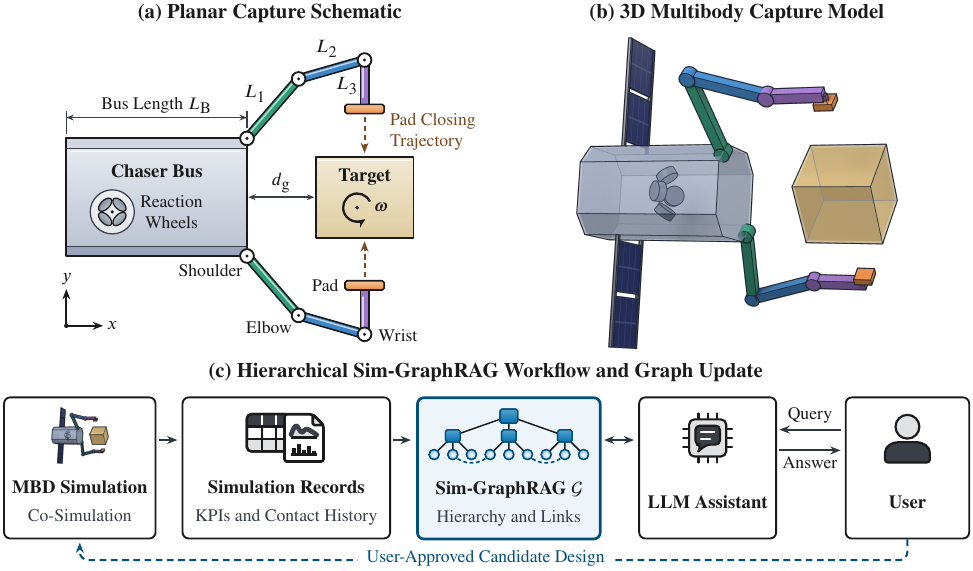}
\caption{Dual-arm space robot capture system and Sim-GraphRAG overview: (a)~planar capture geometry and pad-closing trajectory, (b)~3D multibody capture model at the initial pose, and (c)~hierarchical Sim-GraphRAG workflow.}
\label{fig:framework}
\end{figure}

As shown in Fig.~\ref{fig:framework}(a) and~(b), a free-flying dual-arm space robot captures a box-shaped target undergoing 3D tumbling in zero gravity, with all bodies modeled as uniform rigid bodies using the parameters in Table~\ref{tab:model}. The chaser spacecraft has bus mass $m_{\mathrm{B}}$, cross-section width $W_{\mathrm{B}}$, and length $L_{\mathrm{B}}$. In this attitude-controlled free-flying mode, the chaser carries no thrusters so base translation drifts freely, while four pyramid-mounted reaction wheels~\cite{yoon2014} regulate bus attitude toward its initial orientation $\mathbf{q}_0$:
\begin{equation}
  \boldsymbol{\tau}_{\mathrm{att}} = \mathbf{K}_1 \odot \mathbf{q}_{e,v} - \mathbf{K}_2 \odot \boldsymbol{\omega}_{\mathrm{B}} + \boldsymbol{\omega}_{\mathrm{B}} \times \bigl(\mathbf{J}_{\mathrm{C}}\boldsymbol{\omega}_{\mathrm{B}}\bigr), \qquad \mathbf{u}_{\mathrm{w}} = \mathrm{sat}_{\tau_{\mathrm{w}}}\!\bigl(\mathbf{W}^{+}\boldsymbol{\tau}_{\mathrm{att}}\bigr),
  \label{eq:att-rw}
\end{equation}
where $\boldsymbol{\tau}_{\mathrm{att}} \in \mathbb{R}^3$ is the body-frame attitude control torque, $\mathbf{q}_{e,v}$ is the vector part of the shortest-path attitude error quaternion relative to $\mathbf{q}_0$, $\boldsymbol{\omega}_{\mathrm{B}}$ is the body-frame bus angular velocity, and $\mathbf{J}_{\mathrm{C}}$ is the whole-chaser principal inertia tensor at the initial pose. Here, $\odot$ denotes element-wise multiplication and $\mathbf{K}_1, \mathbf{K}_2 \in \mathbb{R}^3$ are inertia-scaled feedback gains. In the wheel allocation law, $\mathbf{W} \in \mathbb{R}^{3\times 4}$ is the pyramid spin-axis matrix, $(\cdot)^{+}$ denotes the Moore--Penrose pseudoinverse, and $\mathrm{sat}_{\tau_{\mathrm{w}}}(\cdot)$ clips each wheel torque command $\mathbf{u}_{\mathrm{w}} \in \mathbb{R}^4$ to $\pm\tau_{\mathrm{w}}$.

Two symmetric planar arms are mounted on opposite front edges of the chaser bus. Each arm consists of three rigid links of lengths $L_1$, $L_2$, and $L_3$ connected by revolute shoulder, elbow, and wrist joints ($j = 1, 2, 3$), with total arm length $L = L_1 + L_2 + L_3$. To reduce the number of arm design variables, it is assumed that the links have the same linear mass density $\rho_L$ and carry a square end-effector pad of side width $s_{\mathrm{p}} = 0.08L$. Without target-state feedback or wrist force--torque sensors, attitude regulation and arm control operate as decoupled loops with no dynamic feedforward coupling. In the chaser body frame, each pad closes symmetrically at 10\,mm/s without tracking target rotation while keeping its inward normal aligned with the lateral $\pm y$ axis. Closed-form planar inverse kinematics maps this Cartesian path to joint angle and angular-rate references $(q_{\mathrm{ref},j}, \dot{q}_{\mathrm{ref},j})$. Required and applied joint torques follow the adaptive impedance law
\begin{equation}
  \tau_{\mathrm{req},j} = K_{\mathrm{eff},j}\,(q_{\mathrm{ref},j} - q_j) + D_{\mathrm{eff},j}\,(\dot{q}_{\mathrm{ref},j} - \dot{q}_j), \qquad \tau_{\mathrm{app},j} = \mathrm{sat}_{\tau_{\max,j}}\bigl(\tau_{\mathrm{req},j}\bigr),
  \label{eq:torque-cmd}
\end{equation}
where $(q_j, \dot{q}_j)$ are the measured joint angle and angular rate, $(K_{\mathrm{eff},j}, D_{\mathrm{eff},j})$ are the adaptive stiffness and damping gains, and $\tau_{\max,j}$ is the actuator torque limit. Joint torque limits scale linearly with $L$ to maintain consistent static torque margins across arm scales under a shared desired pad force. Attitude-gain tuning, body-frame trajectory scheduling, joint-torque-based force estimation, and post-contact stiffness and reference adaptation are detailed in \ref{app:control}.

The tumbling target has mass $m_{\mathrm{T}}$, cross-section width $W_{\mathrm{T}}$, and length $L_{\mathrm{T}}$, starting at an initial standoff gap $d_{\mathrm{g}} = 0.35L$ ahead of the chaser front face in Fig.~\ref{fig:framework}(a) with initial angular velocity $\boldsymbol{\omega}$. Across nine contact pairs covering the two pads, six arm links, and chaser bus front face against the target, the normal contact force $f_{\mathrm{n}}$ follows a compliant penalty formulation~\cite{hunt1975,lankarani1990} combining power-law stiffness and hysteresis damping:
\begin{equation}
  f_{\mathrm{n}} = \max\!\left[\,k\,\delta^{\,n_{\mathrm{c}}} + c_{\mathrm{b}}(\delta)\,\dot\delta,\; R_{\mathrm{df}}\,k\,\delta^{\,n_{\mathrm{c}}}\right], \qquad \delta \ge 0,
  \label{eq:contact-normal}
\end{equation}
where $\delta$ is the penetration depth, $\dot\delta$ is the penetration rate, $c_{\mathrm{b}}(\delta)$ is the boundary-damped coefficient ramping cubically from zero to $c$ over 0.01\,mm of penetration, and $R_{\mathrm{df}} = 0.25$ is the rebound damping factor. The contact stiffness $k$, exponent $n_{\mathrm{c}}$, and damping coefficient $c$ are listed in Table~\ref{tab:model}. Tangential friction follows a velocity-smoothed Coulomb law with static friction $\mu_{\mathrm{s}} = \mu_{\mathrm{d}} + 0.05$. The dynamic friction coefficient $\mu_{\mathrm{d}}$ is set to 0.70 or 0.10 on the two pad--target contact pairs and fixed at 0.10 on the arm links and bus front face.

\begin{figure}[!tb]
\centering
\includegraphics[width=0.91\linewidth]{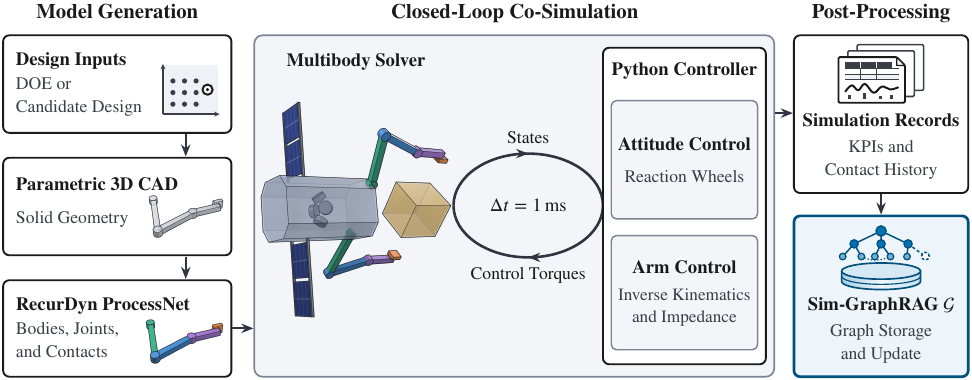}
\caption{Automated MBD co-simulation and graph-construction workflow from parametric CAD modeling to simulation-graph indexing.}
\label{fig:cosim}
\end{figure}

To evaluate this capture model across the design space, the automated MBD co-simulation framework in Fig.~\ref{fig:cosim} is used for both DOE batches and user-approved candidate designs. The simulation environment is implemented using RecurDyn ProcessNet for automated assembly of parametric 3D computer-aided design (CAD) bodies, joints, reaction wheels, and contact pairs, coupled with a Python control interface. During each simulation, the multibody solver advances with a variable integration increment bounded by 1\,ms and exchanges spacecraft, joint, and wheel states with the controller at a $\Delta t = 1$\,ms (1\,kHz) communication interval. From the resulting time-history outputs, the framework extracts summary KPIs and phase-partitioned contact histories to populate the simulation graph in Sections~\ref{sec:definition} and~\ref{sec:records}. The automated co-simulation workflow, graph retrieval, and incremental graph expansion are demonstrated in Supplementary Video~1.

\begin{table}[!tb]
\centering
\caption{Physical and simulation parameters of the dual-arm capture model.}
\label{tab:model}
\footnotesize
\setlength{\tabcolsep}{3.5pt}
\begin{tabularx}{\linewidth}{@{}L P{0.15\linewidth}*{3}{P{0.15\linewidth}}P{0.11\linewidth}@{}}
\toprule
Quantity & Symbol & 250\,kg Class & 500\,kg Class & 1,500\,kg Class & Unit\\
\midrule
Chaser bus mass & $m_{\mathrm{B}}$ & 250 & 500 & 1,500 & kg\\
Bus dimensions & $W_{\mathrm{B}}{\times}W_{\mathrm{B}}{\times}L_{\mathrm{B}}$ & $500{\times}500{\times}750$ & $600{\times}600{\times}900$ & $900{\times}900{\times}1{,}350$ & mm\\
Reaction-wheel momentum capacity & $h_{\mathrm{w}}$ & 12.5 & 25 & 75 & $\mathrm{N\,m\,s}$\\
Reaction-wheel torque limit & $\tau_{\mathrm{w}}$ & 25 & 75 & 500 & $\mathrm{mN\,m}$\\
Target mass & $m_{\mathrm{T}}$ & 55--120 & 95--215 & 245--685 & kg\\
Target width & $W_{\mathrm{T}}$ & 300--400 & 350--450 & 500--700 & mm\\
Target length & $L_{\mathrm{T}}$ & 400--500 & 400--700 & 650--1,050 & mm\\
Target-to-bus mass ratio & $m_{\mathrm{T}}/m_{\mathrm{B}}$ & 0.22--0.48 & 0.19--0.43 & 0.16--0.46 & --\\
Target aspect ratio & $L_{\mathrm{T}}/W_{\mathrm{T}}$ & 1.00--1.50 & 1.13--1.56 & 1.15--1.50 & --\\
Minimum capturable arm length & $L_{\min}$ & 915 & 1,040 & 1,205 & mm\\
Total arm lengths & $L$ & 960 / 1,145 / 1,375 & 1,090 / 1,300 / 1,560 & 1,265 / 1,505 / 1,810 & mm\\
Pad side width ($0.08L$) & $s_{\mathrm{p}}$ & 75 / 90 / 110 & 85 / 105 / 125 & 100 / 120 / 145 & mm\\
Initial bus--target gap ($0.35L$) & $d_{\mathrm{g}}$ & 335 / 400 / 480 & 380 / 455 / 545 & 445 / 525 / 635 & mm\\
\midrule
Link linear mass density & $\rho_{L}$ & \multicolumn{3}{l}{15} & kg/m\\
Joint torque limits per unit arm length & $\tau_{\max,j}/L$ & \multicolumn{3}{l}{8 / 6 / 4} & $\mathrm{N\,m/m}$\\
Pad friction coefficients & $\mu_{\mathrm{d}}$ & \multicolumn{3}{l}{0.70 / 0.10} & --\\
Normal contact stiffness & $k$ & \multicolumn{3}{l}{50,000} & $\mathrm{N/mm^2}$\\
Normal contact exponent & $n_{\mathrm{c}}$ & \multicolumn{3}{l}{2.0} & --\\
Normal contact damping & $c$ & \multicolumn{3}{l}{10} & $\mathrm{N\,s/mm}$\\
Target tumble rate & $\|\boldsymbol{\omega}\|$ & \multicolumn{3}{l}{2--10} & $^\circ$/s\\
Target tumble axis & $\hat{\boldsymbol{\omega}}$ & \multicolumn{3}{l}{Unit sphere ($\hat{\omega}_z \in [-1, 1],\, \varphi \in [0^\circ, 360^\circ)$)} & --\\
Common reference tumble & $\boldsymbol{\omega}_{\mathrm{ref}}$ & \multicolumn{3}{l}{5.0$^\circ$/s about $[0,\, \cos 10^\circ,\, \sin 10^\circ]^{\mathsf{T}}$} & --\\
Simulation duration & $T$ & \multicolumn{3}{l}{177 (ready 5, grasp 86, stabilization 86)} & s\\
\bottomrule
\end{tabularx}
\end{table}

\subsection{Three-layer design of experiments}\label{sec:map}
\begin{figure}[!tb]
\centering
\includegraphics[width=0.9\linewidth]{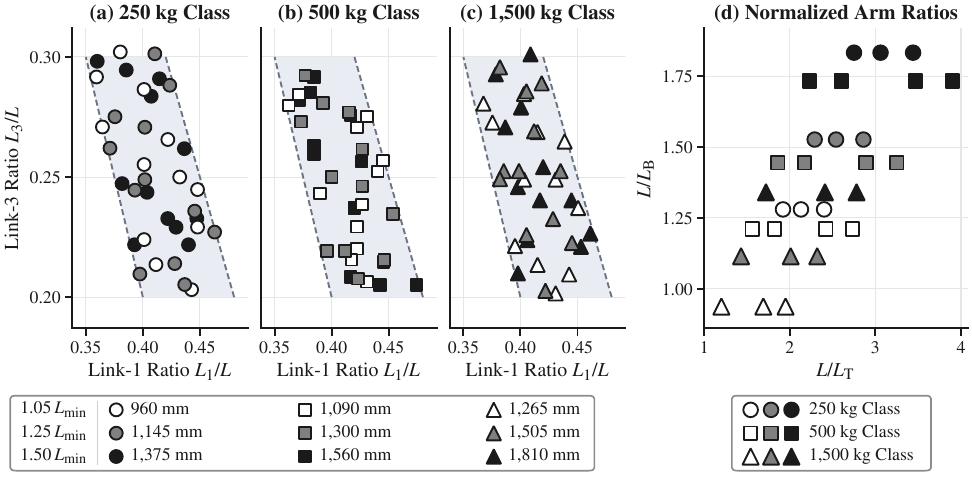}
\caption{Three-layer nondimensional DOE of 108 dual-arm designs: (a)--(c)~link-length ratios $L_1/L$ and $L_3/L$ across the 250, 500, and 1,500\,kg chaser classes, and (d)~normalized arm-length ratios $L/L_{\mathrm{T}}$ and $L/L_{\mathrm{B}}$.}
\label{fig:design_map}
\end{figure}

Applying direct LHS over the dimensional arm lengths, target properties, and tumble vectors in Table~\ref{tab:model} can generate kinematically unreachable arm--target pairs and does not hold individual factors fixed for paired comparison across chaser classes. A three-layer nondimensional DOE is therefore constructed to place the 250, 500, and 1,500\,kg chaser classes in a common design space, as shown in Fig.~\ref{fig:design_map}.

In the first layer, each chaser mass class is paired with four representative box targets covering $m_{\mathrm{T}}/m_{\mathrm{B}} \in [0.16, 0.48]$ and $L_{\mathrm{T}}/W_{\mathrm{T}} \in [1.00, 1.56]$, for 12 targets in total. In the second layer, the total arm length $L$ is scaled by the class minimum capturable length $L_{\min}$, defined as the shortest arm able to reach a two-pad grasp posture over the target envelope. Each class contains 36 arm designs generated from 12 stratified link-ratio combinations at $1.05\,L_{\min}$, $1.25\,L_{\min}$, and $1.50\,L_{\min}$, totaling 108 arm designs across the three classes. The link ratios are sampled over $L_3/L \in [0.20, 0.30]$ and $L_1/L \in [0.50(1 - L_3/L),\, 0.60(1 - L_3/L)]$, with $L_2/L = 1 - L_1/L - L_3/L$, within the same sampling envelope in Fig.~\ref{fig:design_map}(a)--(c). Pairing the 36 arm designs with the four targets in each class gives 432 arm--target pairs, whose normalized arm lengths cover $L/L_{\mathrm{T}} = 1.20\text{--}3.90$ and $L/L_{\mathrm{B}} = 0.94\text{--}1.83$ in Fig.~\ref{fig:design_map}(d).

In the third layer, each of the 432 arm--target pairs is simulated under six 3D tumble conditions stratified evenly across angular rates from 2 to $10^\circ$/s and across the unit-sphere tumble axis $\hat{\boldsymbol{\omega}} = \boldsymbol{\omega}/\|\boldsymbol{\omega}\|$. The tumble sphere is partitioned into six equal $\hat{\omega}_z \in [-1, 1]$ intervals and six $60^\circ$ azimuth sectors $\varphi \in [0^\circ, 360^\circ)$. One mid-rate tumble condition ($5.0^\circ$/s about $\hat{\boldsymbol{\omega}}_{\mathrm{ref}} = [0,\, \cos 10^\circ,\, \sin 10^\circ]^{\mathsf{T}}$) is held fixed across all pairs as a common reference case, while the remaining five conditions vary by pair. Evaluating every tumble condition at both high pad friction ($\mu_{\mathrm{d}} = 0.70$) and low pad friction ($\mu_{\mathrm{d}} = 0.10$) produces a balanced dataset of 5,184 MBD simulations.

\subsection{Capture outcomes and parametric trends}\label{sec:outcome}
Six KPI families are extracted from each simulation for conceptual arm sizing: joint torque metrics, peak pad contact force, residual bus attitude error, reaction-wheel torque and momentum margins, post-capture base drift and residual angular rate, and the capture outcome class. For each joint, the torque metrics record peak applied torque $\tau_{\mathrm{app}}$, peak and mean required torques $\tau_{\mathrm{req}}$, and saturation duration. Under actuator clipping, tracking errors accumulate while adaptive stiffness increases as formulated in \ref{app:control}, so unclipped $\tau_{\mathrm{req}}$ can exceed $\tau_{\max}$ by more than an order of magnitude and serves as a relative overload indicator rather than a motor torque rating.

\begin{figure}[!tb]
\centering
\includegraphics[width=0.89\linewidth]{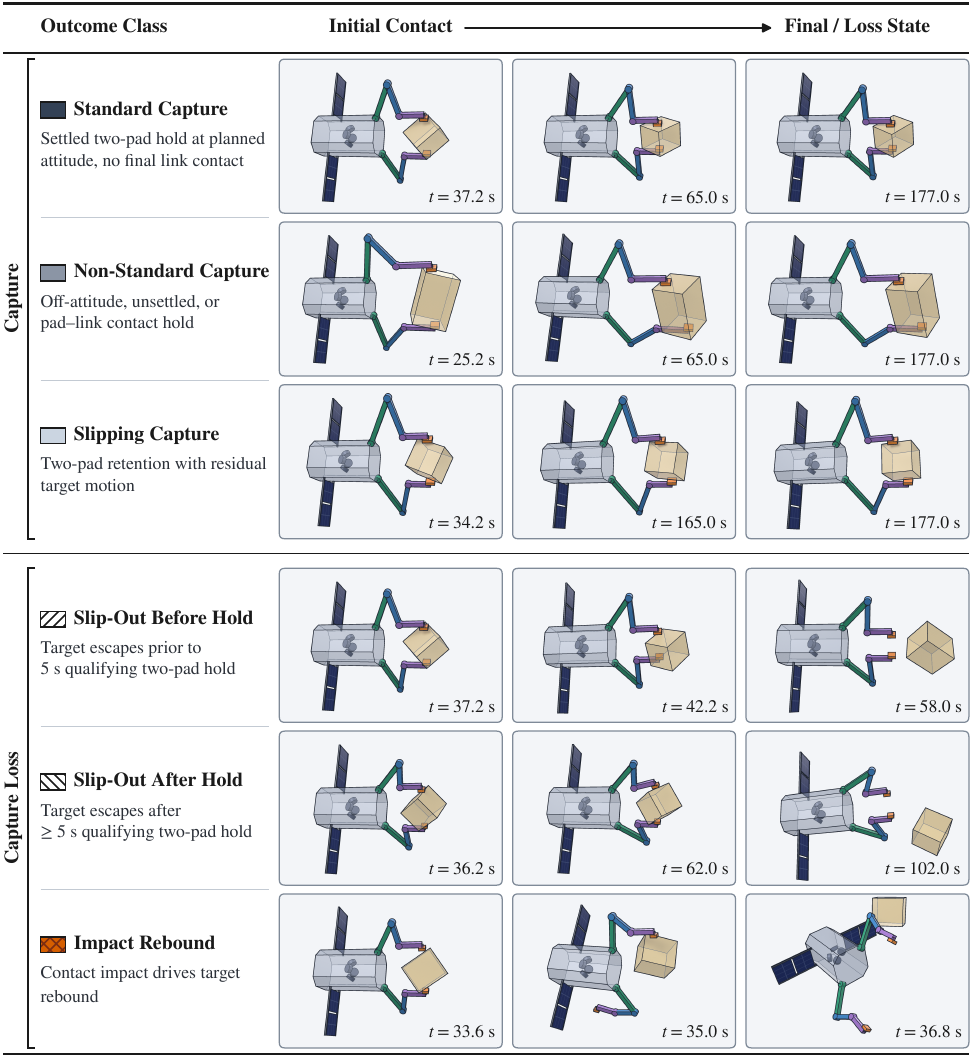}
\caption{Representative simulations of the six capture outcome classes in the 500\,kg chaser class from initial contact to the final state.}
\label{fig:outcomes}
\end{figure}

\begin{figure}[!tb]
\centering
\includegraphics[width=0.91\linewidth]{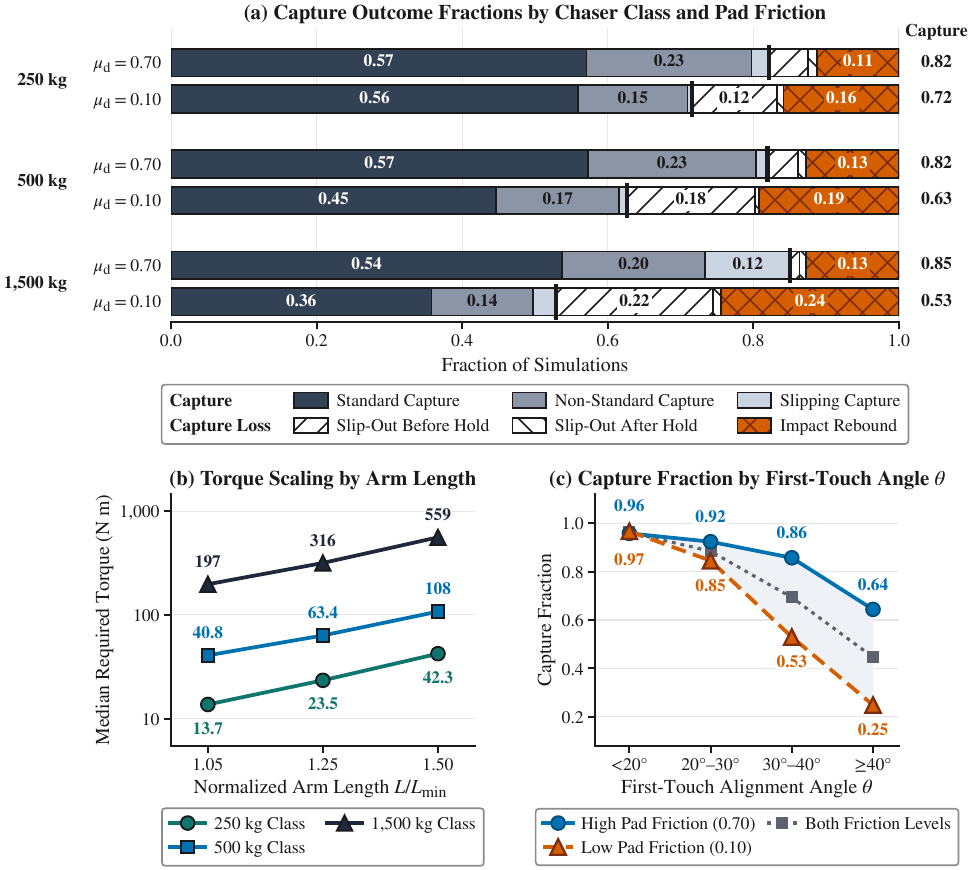}
\caption{Parametric trends across the 5,184-simulation DOE dataset: (a)~capture outcome fractions by chaser class and pad friction, (b)~median contact-phase peak required torque by normalized arm length, and (c)~capture fraction by first-touch alignment angle $\theta$.}
\label{fig:doe_summary}
\end{figure}

Based on the final 10\% of the simulation duration $T$, each simulation is classified into one of six mutually exclusive outcome classes in Fig.~\ref{fig:outcomes}. The three successful capture classes all retain the target at $t = T$ without escape. Standard Capture requires a settled two-pad hold with target spin below $2^\circ$/s, attitude within $30^\circ$ of the planned face-normal orientation, and no sustained link contact in the final window, although brief link contact may occur earlier. Non-Standard Capture retains the target in an off-attitude posture, through sustained link contact or pad--link wedging, or in an unsettled two-pad hold with residual target spin below $0.5^\circ$/s and pad slip below $0.5$\,mm/s. Slipping Capture retains the target between both pads through the final window with residual target spin of at least $0.5^\circ$/s or pad slip of at least $0.5$\,mm/s. Design screening in Section~\ref{sec:evaluation} therefore evaluates both total capture and Standard Capture rates. The three failed classes are grouped as Capture Loss in Figs.~\ref{fig:outcomes} and~\ref{fig:doe_summary}. Slip-Out Before Hold and Slip-Out After Hold correspond to target escape before or after a 5\,s two-pad hold with pad slip below 20\,mm/s, whereas Impact Rebound occurs when severe impact or link contact drives the target out of the capture envelope.

Across the DOE dataset, the overall capture fraction is 0.73 and the Standard Capture fraction is 0.51. As shown in Fig.~\ref{fig:doe_summary}(a), high pad friction maintains capture fractions of 0.82, 0.82, and 0.85 across the 250, 500, and 1,500\,kg chaser classes, with Standard Capture fractions of 0.57, 0.57, and 0.54. At low pad friction, the capture fraction drops with chaser mass to 0.72, 0.63, and 0.53 as larger target inertia increases pad slip and impact loads. Over the same chaser classes, Standard Capture declines from 0.56 to 0.45 and 0.36, while Slip-Out Before Hold increases from 0.12 to 0.22 and Impact Rebound increases from 0.16 to 0.24. Group averages alone do not show how often an individual tumble case reverses outcome when pad friction drops. Across the 2,592 matched friction pairs, 641 capture at high friction but fail at low friction, compared with 104 showing the reverse transition.

Unlike pad friction, increasing arm length from $1.05\,L_{\min}$ to $1.50\,L_{\min}$ within each chaser class scales pad width, joint torque limits, and initial standoff gap proportionally while changing capture fraction by at most 0.03 at either friction level. Longer arms raise contact-phase torque demand. The contact-phase peak required torque of each simulation is defined as the maximum $\tau_{\mathrm{req}}$ across the six joints. As shown in Fig.~\ref{fig:doe_summary}(b), its median increases by a factor of 2.6--3.1 over this range, rising from 13.7 to 42.3\,N\,m in the 250\,kg class, from 40.8 to 108\,N\,m in the 500\,kg class, and from 197 to 559\,N\,m in the 1,500\,kg class. These torque medians are evaluated over valid contact intervals, excluding severe-impact rebounds with numerical contact spikes during sharp-corner or multi-surface collisions. Across pooled targets, dividing $L_3/L$ or $L_1/(L_1+L_2)$ into thirds changes capture fraction by at most 0.03, although link proportions still affect individual pairs.

While pooled arm-length and link-ratio averages show weak main effects, initial contact geometry strongly affects capture stability in Fig.~\ref{fig:doe_summary}(c). Here, $\theta$ denotes the first-touch alignment angle between the pad-closing axis and the nearest target face normal, formulated in Section~\ref{sec:records}, where small angles correspond to face-on alignment and larger angles correspond to oblique edge or corner contact. Capture fraction decreases from 0.96 for $\theta < 20^\circ$ to 0.88 over $20^\circ\text{--}30^\circ$, 0.69 over $30^\circ\text{--}40^\circ$, and 0.45 for $\theta \ge 40^\circ$. Low pad friction steepens this decline at oblique orientations. Below $20^\circ$, both friction levels achieve 0.96--0.97, whereas capture fraction falls from 0.86 at $\mu_{\mathrm{d}} = 0.70$ to 0.53 at $\mu_{\mathrm{d}} = 0.10$ over $30^\circ\text{--}40^\circ$ and from 0.64 to 0.25 for $\theta \ge 40^\circ$. Because capture outcomes depend on DOE factors, friction transitions, and initial contact alignment, conceptual arm sizing requires connecting DOE group statistics with individual contact histories.

\section{Hierarchical Sim-GraphRAG methodology}\label{sec:method}
\subsection{Simulation graph formulation}\label{sec:definition}
Sim-GraphRAG organizes completed MBD simulations into a directed property graph aligned with the three-layer DOE so that an LLM assistant can query exact group statistics together with individual contact histories. The simulation graph is defined by two node sets and three link sets:
\begin{equation}
  \mathcal{G} = \bigl(\mathcal{V}_{\mathrm{grp}} \cup \mathcal{V}_{\mathrm{run}},\; \mathcal{E}_{\mathrm{mem}} \cup \mathcal{E}_{\mathrm{cmp}} \cup \mathcal{E}_{\mathrm{scn}}\bigr),
  \label{eq:graph-tuple}
\end{equation}
where each run node $v_i \in \mathcal{V}_{\mathrm{run}}$ represents one solved MBD simulation and stores $(x_i, \mathbf{y}_i, \mathcal{S}_i)$. Here, $x_i$ denotes the normalized design and encounter inputs, $\mathbf{y}_i$ is the KPI vector, and $\mathcal{S}_i$ is the contact-history scenario record extracted from the time-history data. Each group node $v_g \in \mathcal{V}_{\mathrm{grp}}$ represents one DOE hierarchy group and stores exact group statistics. Hierarchy links $\mathcal{E}_{\mathrm{mem}} \subseteq \mathcal{V}_{\mathrm{grp}} \times (\mathcal{V}_{\mathrm{grp}} \cup \mathcal{V}_{\mathrm{run}})$ encode parent--child group nesting and run membership. Paired comparison links $\mathcal{E}_{\mathrm{cmp}} \subseteq \mathcal{V}_{\mathrm{run}} \times \mathcal{V}_{\mathrm{run}}$ connect opposite-friction pairs with identical arm, target, and tumble inputs, as well as cross-design and cross-target pairs simulated under the common reference tumble. Contact-posture links $\mathcal{E}_{\mathrm{scn}} \subseteq \mathcal{V}_{\mathrm{run}} \times \mathcal{V}_{\mathrm{run}}$, or posture links, connect runs from different arm--target pairs within the same chaser class and pad-friction level that have similar initial contact geometry. Because $\mathcal{G}$ is built directly from the DOE structure and post-processed solver outputs rather than text-extracted entities or general knowledge graphs, exact group statistics in $\mathcal{V}_{\mathrm{grp}}$ remain connected to paired comparisons and contact histories in $\mathcal{V}_{\mathrm{run}}$.

\subsection{Phase-partitioned scenario records}\label{sec:records}
Table~\ref{tab:schema} summarizes the stored content of each graph element in $\mathcal{G}$. Each scenario record $\mathcal{S}_i$ is extracted directly from the simulation time-history outputs without LLM text summarization by partitioning a simulation into up to three dynamic phases. These phases consist of an approach phase before initial contact, a contact phase from first touch to hold onset or target loss, and a hold phase from the onset of a 5\,s two-pad hold to the end of the simulation or subsequent target loss. Each scenario record $\mathcal{S}_i$ stores phase timestamps, contacting body identifiers, first-touch alignment angle $\theta$ and angle interval, and per-joint torque and saturation statistics.

\begin{table}[!tb]
\centering
\caption{Storage schema of hierarchical Sim-GraphRAG.}
\label{tab:schema}
\footnotesize
\renewcommand{\arraystretch}{1.0}
\setlength{\tabcolsep}{4pt}
\begin{tabularx}{\linewidth}{@{}P{0.23\linewidth}P{0.46\linewidth}L@{}}
\toprule
Graph Element & Stored Content & Role in Design Support\\
\midrule
Run inputs $x_i$ & Chaser class, target ratios, $L/L_{\min}$, link ratios, $L/L_{\mathrm{B}}$, $L/L_{\mathrm{T}}$, tumble vector, $\mu_{\mathrm{d}}$ & Factor filtering and scaling across classes\\
\addlinespace[5.98pt]
KPIs $\mathbf{y}_i$ & Joint torque metrics, peak pad force, attitude error, wheel margins, base drift, outcome class & Quantitative screening and margin checks\\
\addlinespace[5.98pt]
Scenario record $\mathcal{S}_i$ & Contact timeline, first-touch body and angle $\theta$, phase torques, saturation duration, pad forces & Contact-sequence and failure diagnosis\\
\addlinespace[5.98pt]
Group hierarchy $\mathcal{V}_{\mathrm{grp}}, \mathcal{E}_{\mathrm{mem}}$ & Exact run counts, capture fractions, outcome and contact-event counts, median contact-phase $\tau_{\mathrm{req}}$ & Population statistics in one read call\\
\addlinespace[5.98pt]
Comparison and posture links $\mathcal{E}_{\mathrm{cmp}}, \mathcal{E}_{\mathrm{scn}}$ & Opposite-friction pairs, cross-design and cross-target pairs, contact-posture neighbors & Single-factor and posture-matched retrieval\\
\bottomrule
\end{tabularx}
\end{table}

Within each active phase, $\mathcal{S}_i$ records per-joint mean applied torque $\tau_{\mathrm{app}}$, peak and mean required torques $\tau_{\mathrm{req}}$, total saturation duration, saturated phase fraction, and longest continuous saturation interval. This phase breakdown distinguishes brief saturation at initial impact from sustained hold-phase saturation even when peak applied torques are identical. Pad contact force is stored as both peak impact force and sustained pad force to separate collision spikes from steady clamping.

The first-touch alignment angle $\theta$ introduced in Section~\ref{sec:outcome} is evaluated immediately before initial contact as the smallest angle between the pad-closing unit vector $\mathbf{c}$ in the chaser frame and the target-frame unit face normals $\mathbf{e}_p$ for $p = 1,2,3$:
\begin{equation}
  \theta = \arccos\!\left(\max_{p=1,2,3} \left|\mathbf{c}^{\mathsf T}\mathbf{R}_{CT}\mathbf{e}_p\right|\right),
  \label{eq:face-angle}
\end{equation}
where $\mathbf{R}_{CT} \in \mathrm{SO}(3)$ transforms target-frame vectors into the chaser frame. Each record logs the first-contact body part and assigns $\theta$ to one of the four Section~\ref{sec:outcome} alignment intervals.

\begin{figure}[!tb]
\centering
\includegraphics[width=0.89\linewidth]{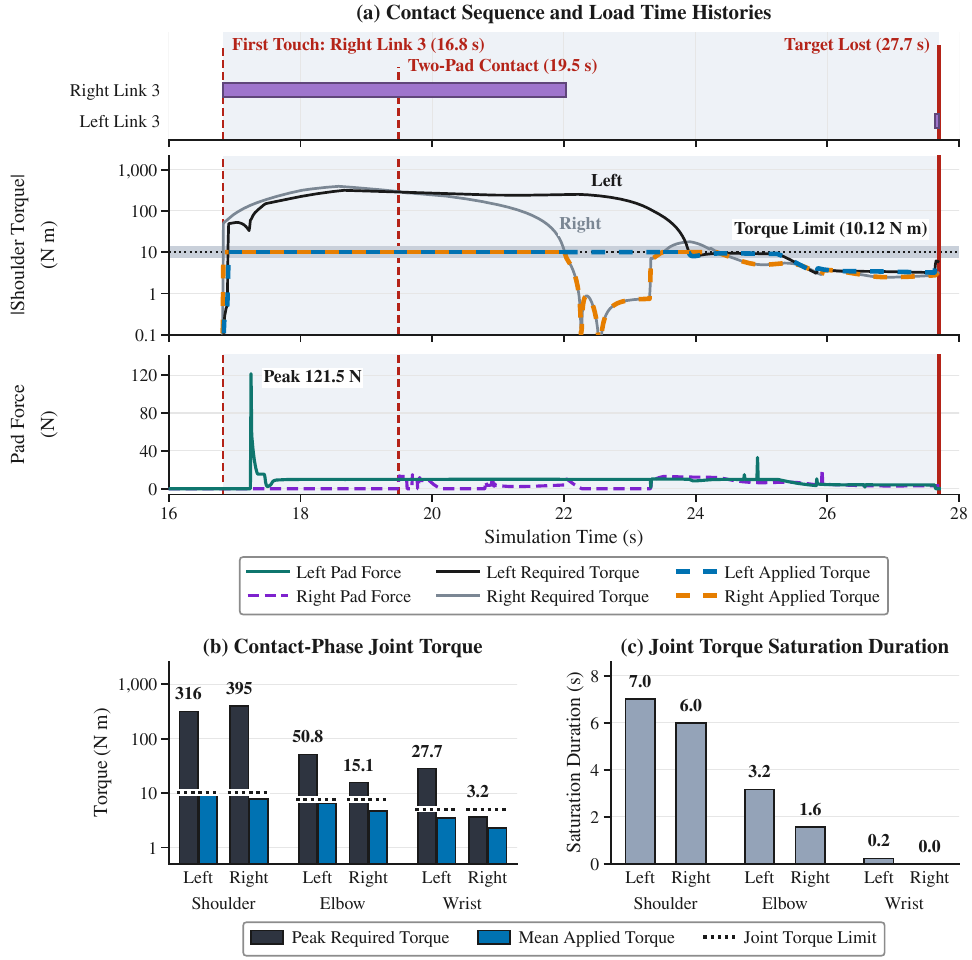}
\caption{Representative capture-loss scenario record in the 1,500\,kg chaser class: (a)~contact sequence, shoulder-torque, and pad-force histories, (b)~contact-phase joint torques, and (c)~joint torque saturation durations.}
\label{fig:run_record}
\end{figure}

To illustrate how $\mathcal{S}_i$ records a failure sequence, Fig.~\ref{fig:run_record} presents a representative capture-loss case in the 1,500\,kg chaser class. In Fig.~\ref{fig:run_record}(a), right link~3 contacts the target at 16.8\,s, the left pad records a 121.5\,N impact peak before two-pad contact at 19.5\,s, and the target escapes at 27.7\,s. In Fig.~\ref{fig:run_record}(b), contact-phase peak required shoulder torque reaches 395\,N\,m against the 10.12\,N\,m limit, saturating the left and right shoulders for 7.0\,s and 6.0\,s in Fig.~\ref{fig:run_record}(c).

\subsection{Graph traversal and incremental update}\label{sec:hierarchy}
\begin{figure}[!tb]
\centering
\includegraphics[width=0.95\linewidth]{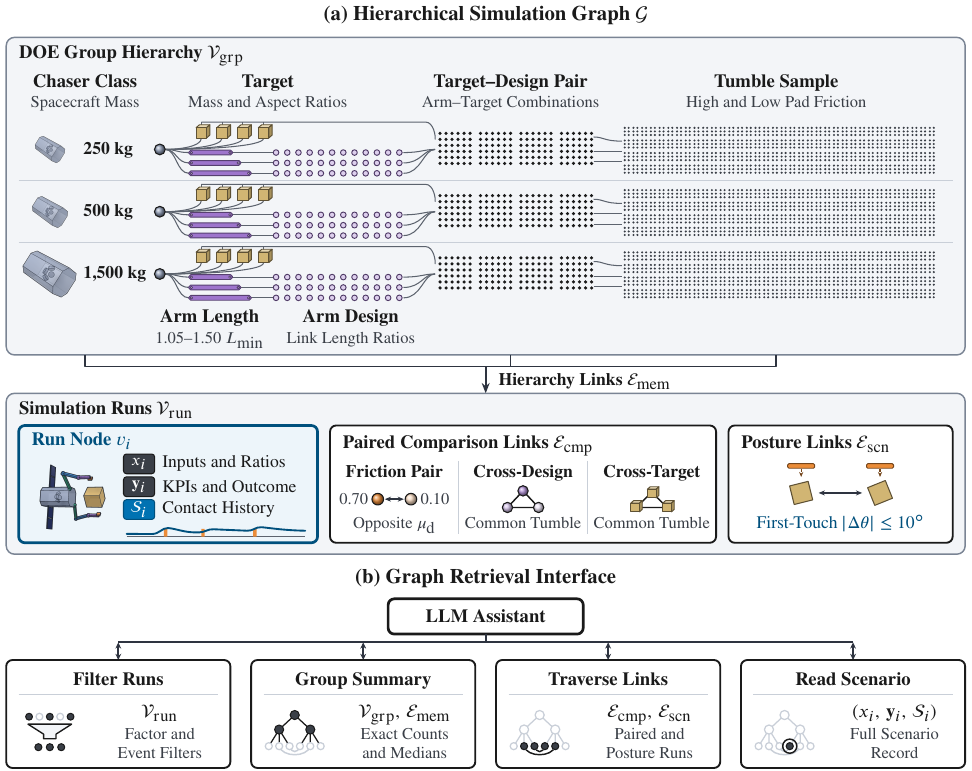}
\caption{Hierarchical Sim-GraphRAG structure and query interface: (a)~simulation property graph $\mathcal{G}$ over DOE group and run nodes, and (b)~four graph read operations.}
\label{fig:hierarchy_reads}
\end{figure}

Across the DOE dataset, the 5,184 run nodes that hold these scenario records are connected through $\mathcal{E}_{\mathrm{mem}}$ to 3,156 group nodes in $\mathcal{V}_{\mathrm{grp}}$ at the chaser-class, target, arm-length, arm-design, target--design, and tumble levels in Fig.~\ref{fig:hierarchy_reads}(a). Paired comparison links $\mathcal{E}_{\mathrm{cmp}}$ connect 19,008 run pairs, consisting of 2,592 opposite-friction pairs together with 15,120 cross-design and 1,296 cross-target pairs under the common reference tumble. Contact-posture links $\mathcal{E}_{\mathrm{scn}}$ connect 974,595 run pairs from distinct arm--target combinations within the same chaser class and friction level whose first-touch alignment angles satisfy $|\theta_i - \theta_j| \le 10^\circ$. Posture links are ordered by increasing $|\theta_i - \theta_j|$ and can be queried from a recorded simulation or from an expected contact angle $\theta_{\mathrm{exp}}$ estimated from input geometry for an unexplored design.

An LLM assistant queries $\mathcal{G}$ through the four read operations in Fig.~\ref{fig:hierarchy_reads}(b), with each multi-run query returning at most 20 run summary records to bound context length:
\begin{enumerate}
\item \textbf{Filter runs}: Nodes in $\mathcal{V}_{\mathrm{run}}$ are selected by discrete DOE factors, capture outcomes, and contact-event flags covering first-touch body part, pre-hold non-pad contacts, and alignment-angle intervals.
\item \textbf{Group summary}: One group node $v_g \in \mathcal{V}_{\mathrm{grp}}$ is read with an optional breakdown by contact-event flags, returning exact simulation counts, capture fractions, paired capture-loss counts, median contact-phase peak required torque, and child-group summaries in a single call.
\item \textbf{Traverse links}: Paired comparison links in $\mathcal{E}_{\mathrm{cmp}}$ or posture links in $\mathcal{E}_{\mathrm{scn}}$ are traversed from a recorded simulation, or posture neighbors matching an expected contact angle $\theta_{\mathrm{exp}}$ are retrieved within the same chaser class and friction level.
\item \textbf{Read scenario}: The complete tuple $(x_i, \mathbf{y}_i, \mathcal{S}_i)$ of a specified run identifier is retrieved for contact-sequence and failure inspection.
\end{enumerate}

In the group-summary and link-traversal operations, paired comparison links $\mathcal{E}_{\mathrm{cmp}}$ quantify single-factor outcome reversals that net group averages conceal. Over all opposite-friction pairs $\mathcal{P}_g$ in group $g$ connected by $\mathcal{E}_{\mathrm{cmp}}$, the count of cases captured at high friction $h$ but lost at low friction $l$ is given by
\begin{equation}
  N_{10}(g) = \sum_{(h,l) \in \mathcal{P}_g} C_h(1 - C_l),
  \label{eq:friction-transition}
\end{equation}
where $C_h, C_l \in \{0,1\}$ are binary capture indicators. Group capture fractions reflect only the net difference between $N_{10}$ and the reverse transition count $N_{01}$, whereas $\mathcal{E}_{\mathrm{cmp}}$ supplies $N_{10}$ in group summaries and returns the paired run identifiers and contact histories upon link traversal.

Beyond querying a fixed archive, the same graph structure supports incremental expansion when new candidate geometries are simulated, as shown in Fig.~\ref{fig:framework}(c) and Fig.~\ref{fig:cosim}. For an unexplored geometry, the LLM assistant inspects neighboring DOE groups and posture-matched records to propose a candidate arm specification and its expected capture behavior. After user approval, the MBD co-simulation framework simulates the candidate design and appends $(x_{\mathrm{new}}, \mathbf{y}_{\mathrm{new}}, \mathcal{S}_{\mathrm{new}})$ with its new group nodes and $\mathcal{E}_{\mathrm{mem}}$, $\mathcal{E}_{\mathrm{cmp}}$, and $\mathcal{E}_{\mathrm{scn}}$ links to form $\mathcal{G}'$, without global refitting.

\section{Evaluation and discussion}\label{sec:evaluation}
\subsection{Comparative evaluation setup}\label{sec:protocol}
To assess both recorded-case retrieval and unexplored design-point prediction, Sim-GraphRAG is compared against three baselines on the same dataset. The four configurations summarized in Fig.~\ref{fig:protocol}(a) and specified in the Supplementary Material are defined as follows:
\begin{enumerate}
\item \textbf{GP-Surrogate}: Squared-exponential GP classifiers and $\log_{10}$ required-torque regressors with automatic relevance determination are fitted offline to the DOE KPI table over 15 standardized inputs, together with chaser bus mass when interpolating between adjacent chaser classes. The torque regressors are trained on the valid contact intervals defined in Section~\ref{sec:outcome}, and the surrogate does not predict contact-history quantities.
\item \textbf{LLM-Direct}: The LLM assistant queries only the flat KPI table, receiving up to 20 rows per tool call.
\item \textbf{Vector-RAG}: Stored scenario records are serialized and encoded into 1,024-dimensional embeddings using the local Qwen3-Embedding-0.6B model~\cite{qwen3embedding2025}. The LLM assistant retrieves up to 20 factor-filtered records ranked by cosine similarity and can look up individual runs by identifier.
\item \textbf{Sim-GraphRAG}: The LLM assistant queries the simulation graph $\mathcal{G}$ through the four read operations in Fig.~\ref{fig:hierarchy_reads}(b).
\end{enumerate}

All three LLM configurations receive identical prompt instructions, encounter conditions, link-ratio intervals, and nondimensional geometric ratios $L/L_{\min}$, $L/L_{\mathrm{T}}$, and $L/L_{\mathrm{B}}$, with no pre-listed catalog of stored design or target identifiers. Each session runs under a tool-call limit of 2, 4, or 8 calls returning at most 20 records per call. Two commercial LLMs are tested in duplicate trials at medium reasoning effort: Claude-Sonnet-5.5 from Anthropic (Claude-Sonnet) and GPT-6.2-Sol from OpenAI (GPT-Sol).

\begin{figure}[!tb]
\centering
\includegraphics[width=0.94\linewidth]{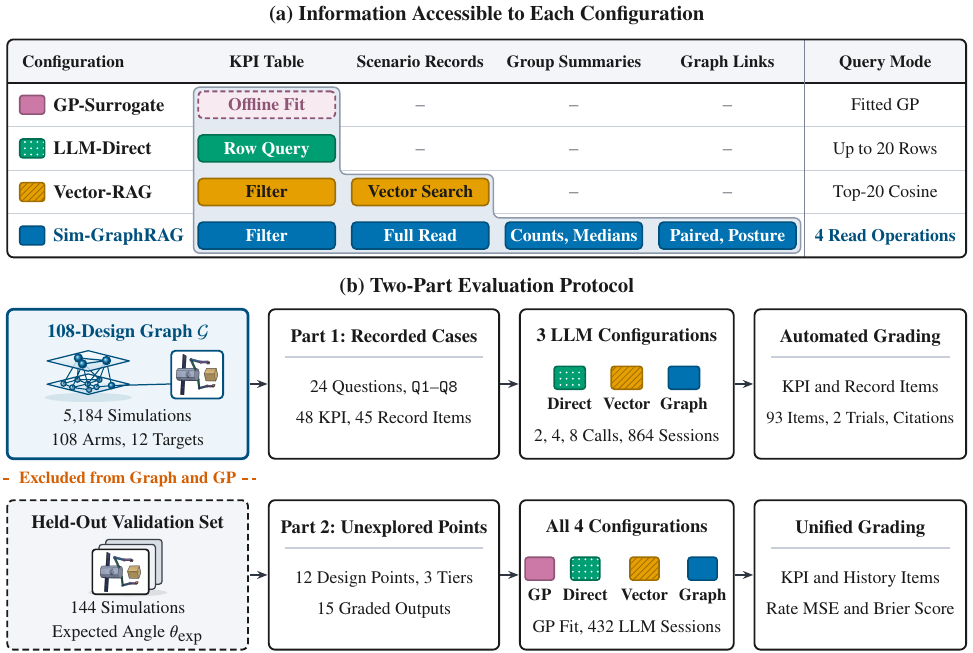}
\caption{Comparative evaluation setup: (a)~information accessible to each configuration, and (b)~two-part protocol for recorded-case retrieval and unexplored design-point prediction.}
\label{fig:protocol}
\end{figure}

As illustrated in Fig.~\ref{fig:protocol}(b), the two-part evaluation begins with Part~1, which tests recorded-case retrieval across 24 questions covering eight query types \texttt{Q1}--\texttt{Q8}, with one question per chaser class in Table~\ref{tab:query-types}. Testing these questions across three LLM configurations, two models, three tool-call limits, and duplicate trials produces 864 sessions. Each question evaluates subsets of 48 to 156 DOE simulations, for 48 KPI items and 45 scenario-record items in total. In screening queries, an arm design is classified as stable under a given friction condition when at least five of the six tumble simulations achieve capture and at least half of those captures are Standard Captures. Factual items are graded programmatically against the dataset using exact matches for discrete identifications and counts, tolerances of $\pm 0.05$ for capture-fraction differences and $\pm 0.10$ for event fractions, and a factor of 1.50 for torques and durations. Cited run identifiers are checked automatically for nonexistent records~\cite{gaoalce}, and full prompts and grading rules appear in the Supplementary Material.

\begin{table}[!tb]
\centering
\caption{Recorded-case query types \texttt{Q1}--\texttt{Q8}, total graded items across the three chaser classes, and DOE subset size per question.}
\label{tab:query-types}
\footnotesize
\renewcommand{\arraystretch}{1.0}
\setlength{\tabcolsep}{3.5pt}
\begin{tabularx}{\linewidth}{@{}l l L *{3}{>{\centering\arraybackslash}p{0.072\linewidth}}@{}}
\toprule
ID & Query Type & Evaluated Quantities & KPI Items & Record Items & DOE Runs\\
\midrule
\texttt{Q1} & Torque-Efficient Link Split & Stable splits at $\mu_{\mathrm{d}}=0.70$, lowest-torque split, non-pad contacts & 9 & 3 & 72\\
\texttt{Q2} & Low-Friction Capture Loss & Paired capture-loss count $N_{10}$, lowest-capture target at $\mu_{\mathrm{d}}=0.10$, capture-loss events & 6 & 6 & 48\\
\texttt{Q3} & Link-3 Ratio Comparison & Capture difference across $L_3/L$ thirds, required torque, loss modes & 6 & 6 & 48\\
\texttt{Q4} & Fast-Tumble Safe Angle & Fast-tumble losses, safe contact-angle ceiling, non-pad contact fraction & 6 & 6 & 144\\
\texttt{Q5} & Peak Required Torque & Target and friction level at peak torque, non-pad contacts, touch-to-hold duration & 6 & 6 & 48\\
\texttt{Q6} & Shorter-Arm Screening & Shorter arms matching baseline capture, friction with lower capture, loss fractions & 6 & 6 & 156\\
\texttt{Q7} & Longer-Arm Stability & Longer arms stable at both friction levels, arm with largest $N_{10}$, failed-capture counts & 6 & 6 & 144\\
\texttt{Q8} & Low-Friction Stable Designs & Arms stable at $\mu_{\mathrm{d}}=0.10$ across two lengths, non-pad contacts, loss time & 3 & 6 & 144\\
\midrule
\multicolumn{3}{@{}l}{Total} & 48 & 45 & --\\
\bottomrule
\end{tabularx}
\end{table}

Part~2 tests prediction at 12 unexplored design points divided equally across the three generalization tiers in Fig.~\ref{fig:protocol}(b): unexplored arm geometries within the sampled chaser classes (Tier~1), unexplored arm and target configurations within the sampled chaser classes (Tier~2), and chaser spacecraft with intermediate masses between the sampled classes (Tier~3). For Tier~3 cases, prompts provide the two adjacent chaser classes and the interpolated minimum capturable length $L_{\min}$. Each design point is validated against six tumble conditions at both friction levels, yielding 144 held-out simulations excluded from $\mathcal{G}$. Testing the 12 points across three LLM configurations, two models, three tool-call limits, and duplicate trials produces 432 LLM evaluation sessions. Because reaction wheels hold bus attitude near its initial orientation and symmetric arm closure induces negligible lateral base motion before contact, initial contact orientation is predictable from input geometry. Every configuration therefore receives the same expected contact angle $\theta_{\mathrm{exp}}$, computed from Eq.~\eqref{eq:face-angle} at the first intersection of the freely rotating target box with the planned pad trajectory. Sim-GraphRAG passes $\theta_{\mathrm{exp}}$ to link traversal to retrieve posture neighbors within $|\theta_j - \theta_{\mathrm{exp}}| \le 10^\circ$ in the same chaser class and friction level, whereas GP-Surrogate and the remaining LLM baselines receive $\theta_{\mathrm{exp}}$ only as an input value.

Fifteen outputs are graded at each design point, consisting of seven point-estimate items and eight probabilistic outputs. The point-estimate items include three KPI quantities (low-friction capture count, low-friction Standard Capture count, and 75th-percentile contact-phase required torque) and four contact-history items derived from the scenario records (median touch-to-hold durations at both friction levels, and pre-hold non-pad contact counts over all 12 runs and over low-friction failed captures). Grading tolerances determined from neighboring designs in $\mathcal{G}$ before validation are $\pm 1$ for low-friction capture, Standard Capture, and failed-capture non-pad contact counts, and $\pm 2$ for the 12-run non-pad contact count. Multiplicative tolerances are 1.50 for low-friction touch-to-hold duration and 2.00 for both high-friction touch-to-hold duration and 75th-percentile required torque, as listed in Table~S1 of the Supplementary Material. The eight probabilistic outputs consist of the capture rates at both friction levels, evaluated by mean squared error (MSE) across the 24 design-point and friction combinations, and the six low-friction per-tumble capture probabilities. Across all low-friction tumble cases, these probabilities are evaluated by the binary Brier score $\mathrm{BS}$~\cite{brier}:
\begin{equation}
  \mathrm{BS} = \frac{1}{n}\sum_{m=1}^{n}(p_m - C_m)^2,
  \label{eq:brier}
\end{equation}
where $n = 72$ is the number of evaluated low-friction tumble cases, $p_m \in [0,1]$ is the predicted capture probability, and $C_m \in \{0,1\}$ is the realized capture outcome. Unanswered point-estimate items are scored as incorrect, and missing probability outputs default to 0.50. Paired differences averaged over both LLMs and all three tool-call limits at each design point are evaluated using two-sided sign and exact Wilcoxon signed-rank tests at $\alpha = 0.05$.

\subsection{Retrieval performance on recorded cases}\label{sec:results-recorded}
\begin{figure}[!tb]
\centering
\includegraphics[width=0.89\linewidth]{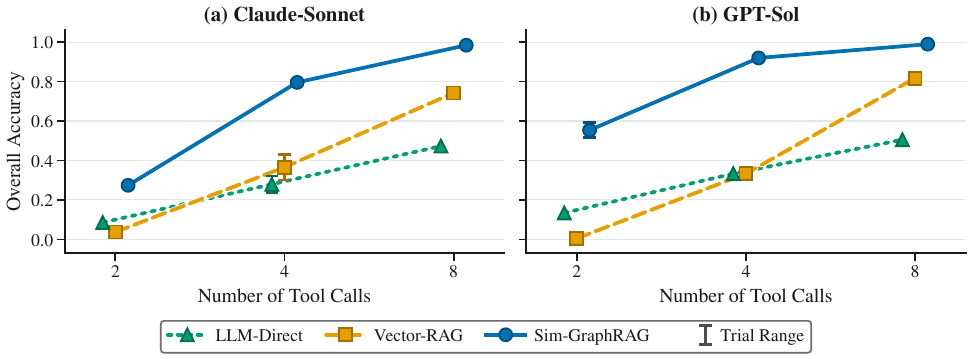}
\caption{Recorded-case overall accuracy across tool-call limits: (a)~Claude-Sonnet and (b)~GPT-Sol.}
\label{fig:score_budget}
\end{figure}

Evaluation begins with Part~1, which assesses recorded-case retrieval across the sessions summarized in Fig.~\ref{fig:score_budget}. Sim-GraphRAG achieves the highest overall accuracy at every tool-call limit for both LLMs. As the tool-call limit increases from 2 to 4 and 8 calls, Sim-GraphRAG accuracy rises from 0.27 to 0.80 and 0.98 for Claude-Sonnet, and from 0.55 to 0.92 and 0.99 for GPT-Sol. At 8 calls, Vector-RAG reaches 0.74 for Claude-Sonnet and 0.82 for GPT-Sol, while LLM-Direct plateaus at 0.47 and 0.51. Inter-trial differences stay within 0.02 for Claude-Sonnet and 0.08 for GPT-Sol under Sim-GraphRAG, compared with up to 0.13 under Vector-RAG.

\begin{figure}[!tb]
\centering
\includegraphics[width=0.89\linewidth]{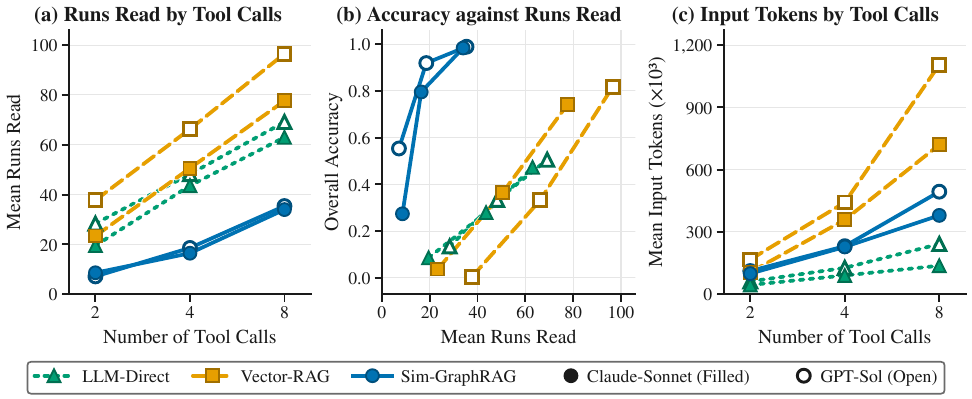}
\caption{Recorded-case retrieval efficiency: (a)~mean runs read across tool-call limits, (b)~overall accuracy against mean runs read, and (c)~mean input tokens across tool-call limits.}
\label{fig:runs_read}
\end{figure}

These accuracy gains are achieved with lower retrieval volume and input-token usage, as shown in Fig.~\ref{fig:runs_read}, where runs read counts distinct simulation records excluding group-summary calls. Across all three tool-call limits, Sim-GraphRAG reads 0.33--0.44 times as many records as Vector-RAG for Claude-Sonnet and 0.19--0.37 times for GPT-Sol in Fig.~\ref{fig:runs_read}(a). At 8 calls, this corresponds to an average of 33.98 and 35.40 runs per question, compared with 77.62 and 96.52 for Vector-RAG, shifting the accuracy--retrieval curve upward in Fig.~\ref{fig:runs_read}(b). Because exact group statistics are retrieved from $\mathcal{V}_{\mathrm{grp}}$ in one summary call, mean cumulative input tokens at 8 calls, including prompt-cached tokens, drop relative to Vector-RAG from 720,000 to 380,000 for Claude-Sonnet and from 1,106,000 to 494,000 for GPT-Sol in Fig.~\ref{fig:runs_read}(c). Mean response time also decreases from 47.6 to 40.0\,s and from 83.5 to 52.3\,s, respectively.

\begin{figure}[!tb]
\centering
\includegraphics[width=0.89\linewidth]{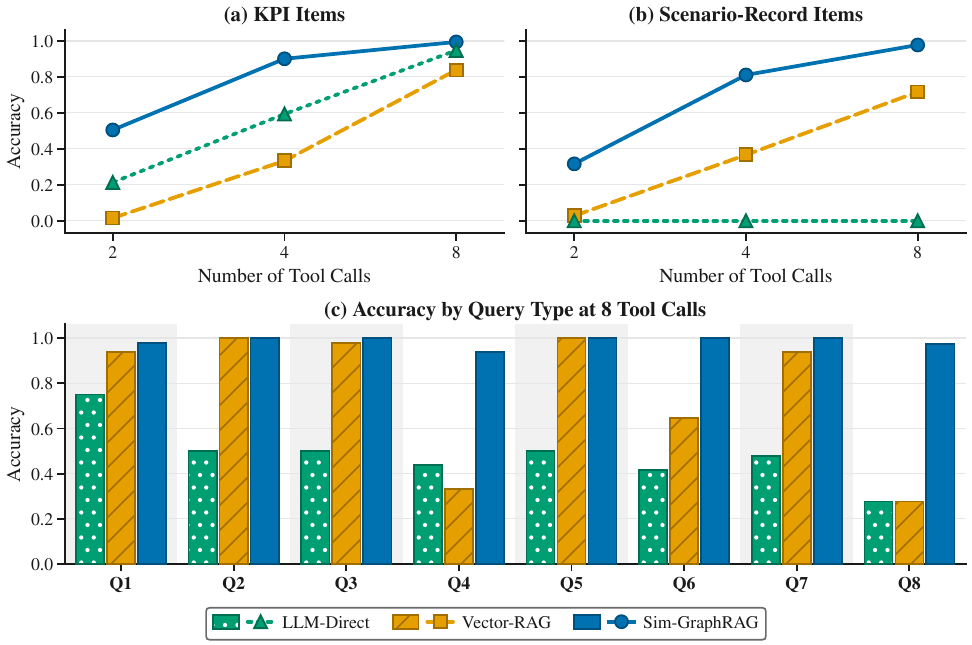}
\caption{Recorded-case accuracy pooled across both LLMs: (a)~KPI items and (b)~scenario-record items across tool-call limits, and (c)~accuracy by query type \texttt{Q1}--\texttt{Q8} at 8 tool calls.}
\label{fig:scores_by_form}
\end{figure}

Separating accuracy into KPI items and scenario-record items clarifies the role of each retrieval representation in Fig.~\ref{fig:scores_by_form}. Pooled across both LLMs at 8 calls, LLM-Direct reaches 0.95 on KPI items in Fig.~\ref{fig:scores_by_form}(a) because summary metrics are stored in the KPI table, whereas it scores 0.00 on scenario-record items across all tool-call limits in Fig.~\ref{fig:scores_by_form}(b) because contact histories are not included in the table. Sim-GraphRAG achieves 0.99 on KPI items and 0.98 on scenario-record items at 8 calls, compared with 0.84 and 0.72 for Vector-RAG. At 2 tool calls, Vector-RAG falls below LLM-Direct because two similarity searches cannot recover complete DOE group counts and leave most items unanswered.

Query-level performance at 8 calls in Fig.~\ref{fig:scores_by_form}(c) depends strongly on the size of the relevant DOE subset. Vector-RAG reaches 0.98--1.00 on smaller subsets (\texttt{Q2}, \texttt{Q3}, and \texttt{Q5}) where 8 calls of 20 records cover the relevant runs. On larger subsets of 144--156 runs, capped similarity search misses part of the population and Vector-RAG drops to 0.28--0.65 on \texttt{Q4}, \texttt{Q6}, and \texttt{Q8}, while reaching 0.94 on \texttt{Q7} where arm-level filtering narrows the pool. Sim-GraphRAG maintains 0.94--1.00 accuracy across all eight query types. On items requiring run-level inspection rather than group statistics, Sim-GraphRAG scores 0.96 for Claude-Sonnet and 0.98 for GPT-Sol at 8 calls, compared with 0.48 and 0.69 for Vector-RAG. For citation faithfulness across all 864 sessions, nonexistent run identifiers were cited 13 times in seven Claude-Sonnet sessions and never with GPT-Sol. At 8 calls, neither Sim-GraphRAG nor Vector-RAG produced nonexistent citations, whereas seven nonexistent citations occurred under LLM-Direct with Claude-Sonnet.

\subsection{Prediction at unexplored design points}\label{sec:results-points}
\begin{figure}[!tb]
\centering
\includegraphics[width=0.91\linewidth]{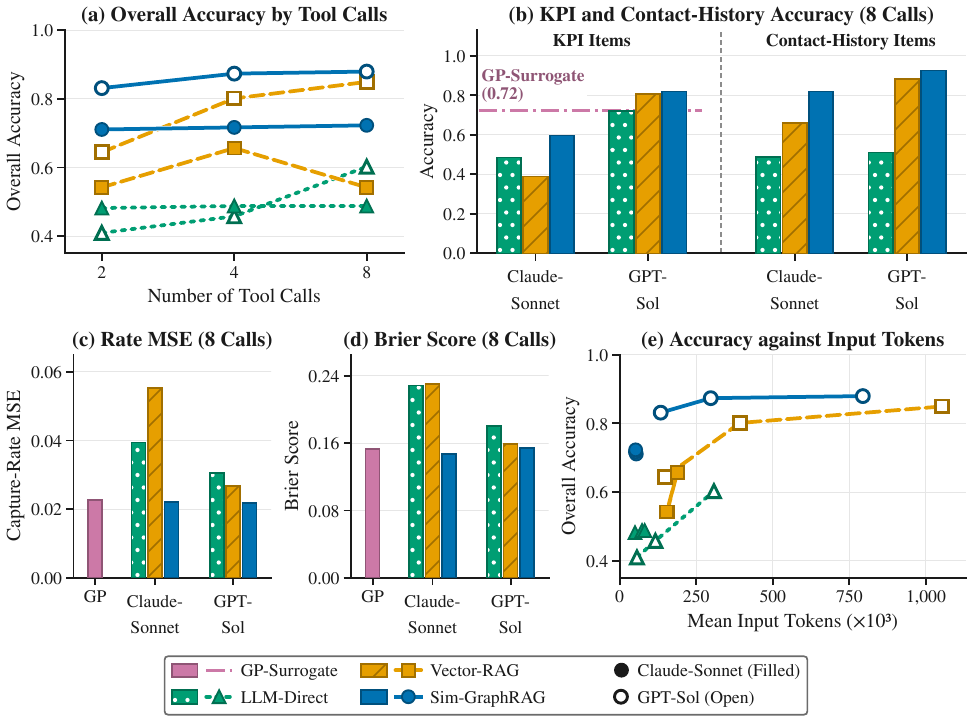}
\caption{Prediction performance across the 12 unexplored design points: (a)~overall accuracy across tool-call limits, (b)~8-call KPI and contact-history accuracy, (c)~8-call capture-rate MSE, (d)~8-call per-tumble Brier score, and (e)~overall accuracy against mean input tokens.}
\label{fig:twelve_points}
\end{figure}

Having verified exact retrieval on recorded cases, the evaluation proceeds to Part~2, which examines whether retrieved group statistics and posture neighbors generalize to the unexplored design points in Fig.~\ref{fig:twelve_points}. For both LLMs and all three tool-call limits, Sim-GraphRAG outperforms Vector-RAG and LLM-Direct on overall accuracy, KPI accuracy, contact-history accuracy, capture-rate MSE, and Brier score. Overall accuracy under Sim-GraphRAG reaches 0.71--0.72 for Claude-Sonnet and 0.83--0.88 for GPT-Sol, compared with 0.54--0.66 and 0.64--0.85 for Vector-RAG in Fig.~\ref{fig:twelve_points}(a). Across the 12 paired design points, Sim-GraphRAG outperforms Vector-RAG in overall accuracy on 11 points (sign $p = 0.0063$, Wilcoxon $p = 0.0015$) and in contact-history accuracy on 10 points (sign $p = 0.0386$, Wilcoxon $p = 0.0039$). It also achieves lower capture-rate MSE on 11 points (sign $p = 0.0063$, Wilcoxon $p = 0.0010$) and lower Brier scores on all points (both $p = 0.0005$). On KPI accuracy, Sim-GraphRAG scores higher on 9 points, which is significant under the exact Wilcoxon test ($p = 0.0361$) though not under the sign test ($p = 0.1460$).

Compared with GP-Surrogate, Sim-GraphRAG achieves capture-rate MSE values of 0.020--0.026 across both LLMs and all three tool-call limits against 0.023 for GP-Surrogate, and Brier scores of 0.15--0.17 against 0.15, as shown at 8 calls in Fig.~\ref{fig:twelve_points}(c) and~(d). Sim-GraphRAG also estimates the four contact-history items outside the scope of GP-Surrogate in Fig.~\ref{fig:twelve_points}(b), reaching accuracies of 0.81--0.82 for Claude-Sonnet and 0.87--0.93 for GPT-Sol. KPI accuracy, by contrast, differs between the two LLMs according to their retrieval depth. GPT-Sol inspects 27.2--52.2 distinct runs per query, mainly through posture links, which supports high contact-history accuracy and raises KPI accuracy to 0.78--0.83 above the 0.72 accuracy of GP-Surrogate. Claude-Sonnet stops after 1.5--1.6 group-summary calls and reads at most 0.8 individual runs per query. Because group nodes store median rather than 75th-percentile torques, group-only retrieval preserves contact-history accuracy for Claude-Sonnet but predicts 75th-percentile torque within tolerance in only 10 of 72 sessions, limiting KPI accuracy to 0.58--0.60.

Across the three generalization tiers, prediction accuracy averaged over all tool-call limits decreases from Tier~1 to Tier~3 as queries move from unexplored designs within the sampled chaser classes to interpolation across adjacent chaser classes. Sim-GraphRAG ranks highest in every tier, reaching 0.74, 0.73, and 0.68 for Claude-Sonnet and 0.92, 0.89, and 0.77 for GPT-Sol. In terms of retrieval cost and repeatability in Fig.~\ref{fig:twelve_points}(e), Sim-GraphRAG lowers input-token usage to 0.27--0.35 times that of Vector-RAG for Claude-Sonnet and 0.75--0.90 times for GPT-Sol. It also narrows the inter-trial spread in predicted capture probabilities from 0.14 to 0.02 and from 0.09 to 0.03, respectively.

\subsection{Iterative design demonstration}\label{sec:evolve-scope}
\begin{figure}[!tb]
\centering
\includegraphics[width=0.97\linewidth]{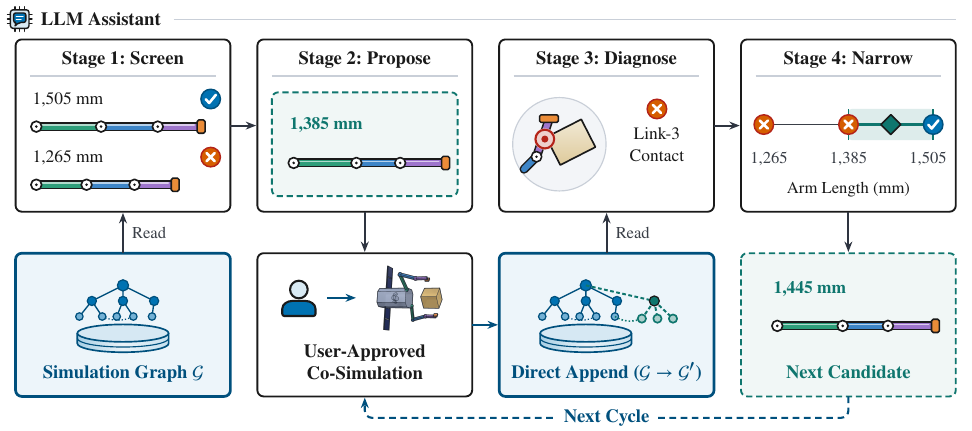}
\caption{Closed-loop four-stage iterative arm-design workflow in Sim-GraphRAG: stored-design screening (Stage~1), candidate proposal with user-approved co-simulation and direct graph append $\mathcal{G} \to \mathcal{G}'$ (Stage~2), failure diagnosis from the appended records (Stage~3), and candidate-interval narrowing for the next cycle (Stage~4). Check and cross marks denote designs that meet or fail the stability criterion.}
\label{fig:workflow}
\end{figure}

\begin{figure}[!tb]
\centering
\includegraphics[width=0.96\linewidth]{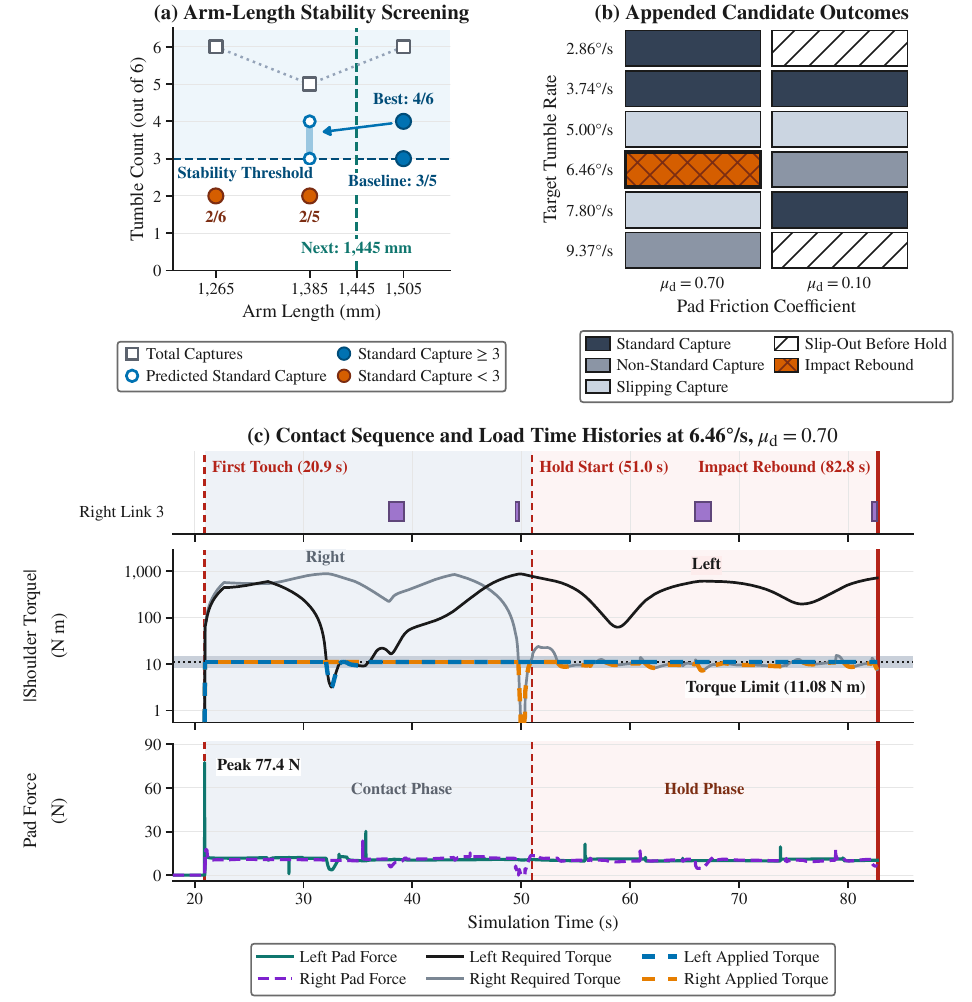}
\caption{Iterative arm-design demonstration for the 1,500\,kg chaser and 685\,kg target: (a)~arm-length stability screening at $\mu_{\mathrm{d}} = 0.70$, (b)~capture outcomes of the 12 appended candidate simulations, and (c)~contact sequence, shoulder-torque, and pad-force histories at 6.46$^\circ$/s and $\mu_{\mathrm{d}} = 0.70$.}
\label{fig:iterative_demo}
\end{figure}

Beyond fixed evaluation queries, a four-stage iterative design demonstration was conducted with Claude-Sonnet on an isolated copy of $\mathcal{G}$ to examine closed-loop arm revision, as illustrated in Fig.~\ref{fig:workflow}. The design task considered the 1,500\,kg chaser capturing the 685\,kg target at $\mu_{\mathrm{d}} = 0.70$. The baseline 1,505\,mm arm at $1.25\,L_{\min}$ has link lengths of 600, 525, and 380\,mm and a single-arm mass of 27.18\,kg including the end-effector pad. This baseline meets the Section~\ref{sec:protocol} stability criterion with five captures out of six tumbles including three Standard Captures. In the first stage, the prompt asked whether a shorter, lighter arm stored in $\mathcal{G}$ met the same criterion. In three read calls, the assistant screened all 12 stored 1,265\,mm designs at $1.05\,L_{\min}$ in Fig.~\ref{fig:iterative_demo}(a) and confirmed that none passed. The best geometry at 1,265\,mm (link lengths of 465, 445, and 355\,mm) achieved six captures but only two Standard Captures, while the other four tumbles ended in Slipping Captures with sustained shoulder and elbow torque saturation.

In the second stage, a follow-up prompt asked the assistant to propose an unexplored shorter candidate. The assistant first compared the 1,265\,mm and 1,505\,mm length groups across the 1,500\,kg chaser class at $\mu_{\mathrm{d}} = 0.70$ using three group-summary calls, finding that Standard Captures increased from 129 to 170 while Slipping Captures decreased from 53 to 27 with longer arms. On the 685\,kg target, the top stored 1,505\,mm design (link lengths of 630, 440, and 435\,mm) achieved six captures with four Standard Captures. The assistant scaled this geometry by 0.92 to propose an unexplored 1,385\,mm candidate at $1.15\,L_{\min}$ with link lengths of 580, 405, and 400\,mm. Including the end-effector pad, single-arm mass decreased by 2.53\,kg to 24.65\,kg. From neighboring designs, the assistant estimated five to six captures with three to four Standard Captures and noted that two Standard Captures would fall below the 50\% threshold. After user approval and kinematic reachability checks, 12 parallel MBD simulations covering all six tumbles at both friction levels finished in 18.9\,min to populate both friction groups and paired comparison links, and the resulting records were appended directly to $\mathcal{G}$ to form $\mathcal{G}'$. This update expanded the graph from 5,184 to 5,196 runs and added 9 group nodes, 78 paired comparison links, and 4,845 posture links without refitting global model parameters.

The outcomes of the appended simulations are shown in Fig.~\ref{fig:iterative_demo}(b). At $\mu_{\mathrm{d}} = 0.70$, the candidate achieved five captures (two Standard, two Slipping, and one Non-Standard Capture) and one failed capture. At $\mu_{\mathrm{d}} = 0.10$, it achieved four captures and two Slip-Out Before Hold losses. Because only two of the five high-friction captures were Standard Captures, the candidate failed the 50\% threshold, and link-3 contact occurred in all six high-friction runs. Fig.~\ref{fig:iterative_demo}(c) shows the high-friction failure at 6.46$^\circ$/s. Initial left-pad contact at 20.9\,s produced a brief 77.4\,N impact peak, after which both shoulders saturated against the 11.08\,N\,m limit. Right link~3 then contacted the target twice before a 31.7\,s two-pad hold began at 51.0\,s. During the hold phase, the left shoulder and elbow remained continuously saturated, and repeated right link-3 contacts destabilized the grasp at 82.7\,s, leading to Impact Rebound at 82.8\,s. In the third stage, when both prompts were repeated on $\mathcal{G}'$, the assistant retrieved the six newly appended high-friction runs in three read calls per prompt and diagnosed both the Standard Capture shortfall and hold-phase link-3 contact. In the fourth stage, the assistant narrowed the candidate interval to 1,385--1,505\,mm and proposed a 1,445\,mm arm at $1.20\,L_{\min}$ with link lengths of 605, 420, and 420\,mm for the next cycle.

\section{Conclusion}\label{sec:conclusion}
This study presented a hierarchical Sim-GraphRAG framework for LLM-assisted conceptual design of a free-flying dual-arm space robot capturing tumbling targets. A three-layer nondimensional DOE was coupled with an automated MBD co-simulation framework to evaluate 108 kinematically feasible arm designs across three chaser mass classes in 5,184 compliant-contact simulations. From the time-history outputs, completed simulations were organized into a directed property graph connecting summary KPIs with phase-partitioned contact histories through group summaries, paired comparison links, and contact-posture links. In evaluations with two commercial LLMs on recorded-case queries, Sim-GraphRAG achieved higher accuracy than dense text retrieval and flat KPI-table querying at every tool-call limit with fewer retrieved records, and resolved contact-sequence and failure-mode questions that cannot be answered from KPI tables. At 12 unexplored design points, the framework outperformed dense text retrieval with lower input-token usage, matched the capture-probability accuracy of a GP surrogate, and estimated contact-history quantities not provided by KPI-based surrogates. In the closed-loop design demonstration, appending user-approved candidate simulations directly to the graph without surrogate refitting supported failure diagnosis and iterative arm-length revision.

The present physical model treats the spacecraft, manipulator links, and box-shaped target as rigid bodies under symmetric pad closure, and the unexplored-point evaluation covers 12 design points. Within this scope, the significance of this study is that it proposes a graph-based knowledge representation that can be effective in LLM-assisted design frameworks providing design guidance from large simulation datasets. Because the hierarchical graph preserves population-level DOE trends and individual contact histories, an LLM assistant can retrieve recorded cases, estimate outcomes at unexplored design points, and diagnose capture failures from the same structure.

Future work will focus on refining the simulation model with flexible contact pads and more realistic mission and contact conditions, and on adding subsystem models such as alternative control laws, base thrusters, and target-recognition sensors. As higher-fidelity models increase the cost of each simulation, the reuse of completed simulations through the proposed graph becomes more important. An extension of the proposed approach to other systems that require costly multibody simulation, such as on-orbit assembly robots and docking mechanisms, can support the conceptual design of space systems to be developed in the future.

\appendix
\section{Attitude and adaptive impedance control}\label{app:control}

This appendix specifies the gain tuning, trajectory scheduling, and post-contact adaptation laws for the decoupled attitude and arm controllers in Section~\ref{sec:simulation}. In Eq.~\eqref{eq:att-rw}, the initial chaser attitude quaternion $\mathbf{q}_0$ is latched at $t = 0$, and $\mathbf{q}_{e,v}$ is the vector part of $\mathbf{q}^{*} \otimes \mathbf{q}_0$ enforced with a non-negative scalar part for shortest-path rotation. To maintain uniform closed-loop attitude dynamics across chaser classes and arm scales, per-axis gains along $\alpha \in \{x, y, z\}$ scale with the whole-chaser principal moments of inertia $J_{\mathrm{C},\alpha}$ (bus, reaction wheels, and both arms at the initial pose) as $K_{1,\alpha} = 2 J_{\mathrm{C},\alpha}\omega_{\mathrm{n,att}}^2$ and $K_{2,\alpha} = 2\zeta_{\mathrm{att}} J_{\mathrm{C},\alpha}\omega_{\mathrm{n,att}}$. The controller uses damping ratio $\zeta_{\mathrm{att}} = 1/\sqrt{2}$, settling time $t_{\mathrm{s}} = 120$\,s, and natural frequency $\omega_{\mathrm{n,att}} = 8 / (\zeta_{\mathrm{att}} t_{\mathrm{s}})$. The four reaction wheels are arranged in a symmetric pyramid with azimuth half-angle $45^\circ$ and elevation angle $\arctan(1/\sqrt{2}) = 35.26^\circ$ to form $\mathbf{W}$. Each wheel command is clipped to $\pm\tau_{\mathrm{w}}$ in Table~\ref{tab:model} and accepts only deceleration torque whenever wheel speed reaches the 6,000\,rpm rated limit corresponding to $h_{\mathrm{w}}$.

In the chaser body frame, each end-effector pad starts in the capture-ready pose at a 400\,mm lateral standoff outside the initial nominal target $\pm y$ face plane and holds this pose during the ready interval (0--5\,s). During the grasp interval (5--91\,s), the pad reference accelerates over a 1.0\,s smooth ramp to 10\,mm/s along $\mp y$ toward a 5\,mm nominal press-in. This profile covers the 405\,mm travel in 41\,s and includes a 45\,s post-contact settling margin to form the 86\,s grasp window. An equal 86\,s stabilization interval (91--177\,s) then evaluates post-capture attitude recovery and hold retention, giving the simulation duration $T = 177$\,s in Table~\ref{tab:model}. Closed-form planar inverse kinematics generates $(q_{\mathrm{ref},1}, q_{\mathrm{ref},2})$, while the wrist reference $q_{\mathrm{ref},3}$ compensates measured $q_1 + q_2$ to keep the inward pad normal aligned with $\mp y$. Nominal joint stiffness and damping gains scale with the reflected joint inertias $J_j$ in $\mathrm{kg\,m^2}$ at damping ratio $\zeta = 1.1$ according to $K_{0,j} = J_j \omega_{\mathrm{n},j}^2$ and $D_{0,j} = 2\zeta J_j \omega_{\mathrm{n},j}$, with $\omega_{\mathrm{n},1} = \omega_{\mathrm{n},2} = 3.0$\,rad/s. For a desired normal pad force of $F_{\mathrm{d}} = 5.0$\,N and an allowable steady-state pad tilt of $\theta_{\mathrm{t}} = 1^\circ$, the wrist natural frequency is set to $\omega_{\mathrm{n},3} = \min(\kappa_3\omega_{\mathrm{n},1},\, 0.1\pi/\Delta t,\, 0.3\omega_{\mathrm{c}})$. Here, $\kappa_3 = \max\bigl(1,\, \sqrt{F_{\mathrm{d}}L_3 / (\theta_{\mathrm{t}} J_3 \omega_{\mathrm{n},1}^2)}\bigr)$ is evaluated with $L_3$ in meters and $\theta_{\mathrm{t}}$ in radians, and $\omega_{\mathrm{c}} = L_3\sqrt{k_{\mathrm{lin}}/J_3}$ is the linearized wrist--contact natural frequency obtained from the tangent contact stiffness $k_{\mathrm{lin}} = n_{\mathrm{c}}k(F_{\mathrm{d}}/k)^{(n_{\mathrm{c}}-1)/n_{\mathrm{c}}}$ converted to N/m at $F_{\mathrm{d}}$. This scaling bounds steady-state pad tilt within $1^\circ$ under $F_{\mathrm{d}}$, unless limited by the sampling bound $0.1\pi/\Delta t$ or the contact-resonance bound $0.3\omega_{\mathrm{c}}$.

Without wrist force--torque sensors, the normal pad force for impedance adaptation is estimated quasi-statically from the prior-cycle applied joint torques $\boldsymbol{\tau}_{\mathrm{app,prev}} \in \mathbb{R}^3$, neglecting link inertia and base coupling:
\begin{equation}
  \widehat{\mathbf{w}} = \bigl(\mathbf{J}(\mathbf{q})^{\mathsf{T}}\bigr)^{+}\boldsymbol{\tau}_{\mathrm{app,prev}}, \qquad F_{\mathrm{raw}} = \max\!\bigl(0,\;\mathbf{n}^{\mathsf{T}}\widehat{\mathbf{w}}_{1:2}\bigr), \qquad \widehat{F} = \mathrm{LPF}_{\tau_f}(F_{\mathrm{raw}}),
  \label{eq:force-est}
\end{equation}
where $\widehat{\mathbf{w}} = [\widehat{F}_x, \widehat{F}_y, \widehat{M}_z]^{\mathsf{T}}$ is the estimated planar wrench in N and N\,m, and $\mathbf{J}(\mathbf{q})$ is the $3\times 3$ planar Jacobian at joint-angle vector $\mathbf{q} = [q_1, q_2, q_3]^{\mathsf{T}}$ with translational rows in m/rad and angular row $[1,1,1]$ in rad/rad. Here, $\mathbf{n} \in \mathbb{R}^2$ is the inward pad unit normal and $\mathrm{LPF}_{\tau_f}$ is a first-order low-pass filter with time constant $\tau_f = 0.05$\,s. Contact engagement is latched once the unfiltered force satisfies $F_{\mathrm{raw}} > 0.5$\,N. Thereafter, the lateral pad reference position $d_{\mathrm{ref}}$ is updated according to $\dot{d}_{\mathrm{ref}} = -\gamma(F_{\mathrm{d}} - \widehat{F})$ toward $F_{\mathrm{d}}$ at gain $\gamma = 0.4$\,mm/(N\,s), bounded by a $0.1065L$ press-in limit and a 10\,mm retreat limit.

After contact engagement, a non-decreasing, rate-limited scaling factor $s_j(t) \ge 1$ starting from 1 with $0 \le \dot{s}_j \le 4.0$/s ramps toward
\begin{equation}
  s_j^{\star}(t) = \min\!\left(\,s_{\max,j},\; 1 + \alpha_j\,\frac{\widehat{F}}{F_0} + \beta_j\,\frac{|e_j|}{e_0}\right), \qquad K_{\mathrm{eff},j} = s_j K_{0,j}, \quad D_{\mathrm{eff},j} = \sqrt{s_j}\,D_{0,j},
  \label{eq:adapt-scale}
\end{equation}
where $e_j = q_{\mathrm{ref},j} - q_j$ is the joint tracking error, $K_{\mathrm{eff},j}$ and $D_{\mathrm{eff},j}$ preserve the damping ratio, and $s_j$ ramps to $s_{\max,j}$ whenever $F_{\mathrm{raw}} < 0.5$\,N indicates contact loss. Here, $F_0 = 2.0$\,N and $e_0 = 0.05$\,rad are reference normalization constants. For the proximal joints $j = 1, 2$, $|e_j|$ in Eq.~\eqref{eq:adapt-scale} is replaced by $\max(|e_1|, |e_2|)$ with adaptation gains and upper bound $(\alpha_j,\beta_j,s_{\max,j}) = (2.0,1.0,8.0)$, whereas the wrist joint $j = 3$ uses $|e_3|$ directly with $(2.0,3.0,4.0)$ to preserve pad alignment. Substituting $(K_{\mathrm{eff},j}, D_{\mathrm{eff},j})$ into Eq.~\eqref{eq:torque-cmd} yields the joint torques at each 1\,ms interval. During sustained saturation against $\pm\tau_{\max,j}$, tracking error $q_{\mathrm{ref},j} - q_j$ accumulates while $s_j$ increases up to $8.0$ on the shoulder and elbow, so unclipped $\tau_{\mathrm{req},j}$ quantifies relative joint deflection and overload demand rather than the motor torque needed to execute the capture.

\section{Supplementary material}\label{app:supp}
Supplementary material associated with this article is provided in the following two files:
\begin{itemize}
\item \texttt{Supplementary\_Material\_S1-S3.pdf}: Baseline model specifications, programmatic grading rules, and query questions for the recorded-case and unexplored design-point evaluations in Sections~S1--S3.
\item \texttt{Supplementary\_Material\_Video1.mp4} (Supplementary Video~1): Overview of free-flying dual-arm capture dynamics, automated multibody co-simulation, Sim-GraphRAG retrieval, and incremental graph expansion from user-approved candidate designs.
\end{itemize}

\section*{Acknowledgements}
This work was supported by the InnoCORE program of the Ministry of Science and ICT, Republic of Korea (N10250155).

\FloatBarrier
\bibliographystyle{elsarticle-num-names}
\bibliography{References}

\end{document}